\documentclass[10pt,letterpaper]{jingdong}
\usepackage{amsmath,amssymb,amsfonts}
\usepackage{booktabs}
\usepackage{enumitem}
\usepackage{algorithm}
\usepackage{algpseudocode}
\usepackage{graphicx}
\usepackage{subcaption}
\usepackage{float}
\usepackage{placeins}

\author[*]{YuJia Hu}
\author[*]{LuYao Wang}
\author[*]{JingYi Yuan}
\author[*]{JingFu Sun}
\author[*]{GangYi Li}
\author{ChenJun Ma}
\author{Ge Gao}
\author{JiaJun Liu}
\author{JiaWei Han}
\author{ZongHao Qi}
\author[*,\dagger]{TingTing Gao}
\author[\dagger,\ddagger]{JianYong Wang}
\author[\dagger,\ddagger]{Xu Yang}
\affiliation{JD.COM}
\contribution[*]{Equal Contribution}
\contribution[\dagger]{Project Lead}
\contribution[\ddagger]{Corresponding Authors}

\title{JoyInside-Perception-VL: Two-Stage Predictive-Encoder Self-Distillation for Codec-Based Video-Language Models}
\abstract{Vision--language models (VLMs) have made substantial progress in video
understanding and can support proactive interaction by interpreting successive
visual observations. However, encoding each frame independently can increase
response latency by introducing redundant visual tokens for unchanged scene
content. The challenge is to reduce this
redundancy while preserving subtle changes that reveal brief actions or state
transitions. We introduce JoyInside-Perception-VL, a codec-based VLM that
retains native visual tokens for reference frames and represents predictive
frames with compact tokens encoding motion and prediction residuals. We
train Qwen3.5-9B as a full-frame teacher for video understanding using
supervised fine-tuning followed by group relative policy optimization. The student
inherits the teacher's frozen backbone, and two-stage self-distillation
updates only the student's predictive encoder (P-tokenizer).
Without question--answer annotations, Stage~A
aligns the student's final-layer hidden state at the end of each predictive
frame with the teacher's state at the corresponding frame boundary.
Stage~B distills the teacher's next-token distributions on shared prefixes
from annotated or student-generated responses and minimizes cross-entropy
on annotated answers. On seven of the nine video understanding benchmarks,
the student's accuracy is within one percentage point of the teacher's. In a
separate evaluation on 1,200 examples, the student uses 84.23\% fewer visual
tokens than the teacher. Under a shared per-example visual-token cap, its aggregate
weighted score exceeds that of the strongest compression baseline by 3.04
percentage points. With reference frames and token count held fixed,
replacing predictive tokens with those from another video reduces accuracy
more on motion-dependent questions than on questions about static content.
}

\begin{document}
\maketitle

\section{Introduction}

Video understanding and proactive interaction can require vision--language
models (VLMs) to process long sequences of visual observations. VLMs commonly
encode each sampled frame independently, producing redundant visual tokens for
objects and backgrounds that persist across frames. These tokens lengthen the
visual prefix that the language model processes during prefill and can increase
response latency~\citep{framefusion2025,hou2026adacodec}. A lower frame sampling rate reduces
the number of input tokens at the risk of missing brief actions or state transitions
relevant to the task. The challenge is therefore to design a sparse video
representation and train its encoder efficiently so that a VLM can achieve video
understanding performance comparable to that obtained with the full visual token
sequence.

Existing approaches compress video by merging similar visual tokens, pruning less
informative ones, or retaining features relevant to an
instruction~\citep{framefusion2025,hicom2025}. Predictive coding exploits redundancy
between successive frames. AdaCodec retains native image tokens for reference frames
(I frames) and represents predictable frames (P frames) with compact codes derived
from motion and prediction residuals~\citep{hou2026adacodec}. RESUME uses these
signals to update a latent state across the frames that follow each reference
frame~\citep{resume2026}. Both methods use feature-level supervision to train their
predictive encoders and then adapt the language model with those encoders frozen.
CRAFT and Foveated Compression train compressors on RGB-derived features with the
VLM backbone frozen~\citep{craft2026,foveated2026}.

However, training a predictive encoder to preserve the video understanding
capabilities of a frozen VLM poses a supervision problem. An answer-level objective
constrains the final response and provides only indirect feedback on individual P
frames. A model may answer correctly using a reference frame or cues in the question
even when the predictive tokens omit relevant temporal evidence. This motivates
training the predictive encoder with supervision on both the VLM's contextual states
at individual predictive frames and its answer predictions.

\begin{figure}[!htbp]
\centering
\includegraphics[width=\linewidth]{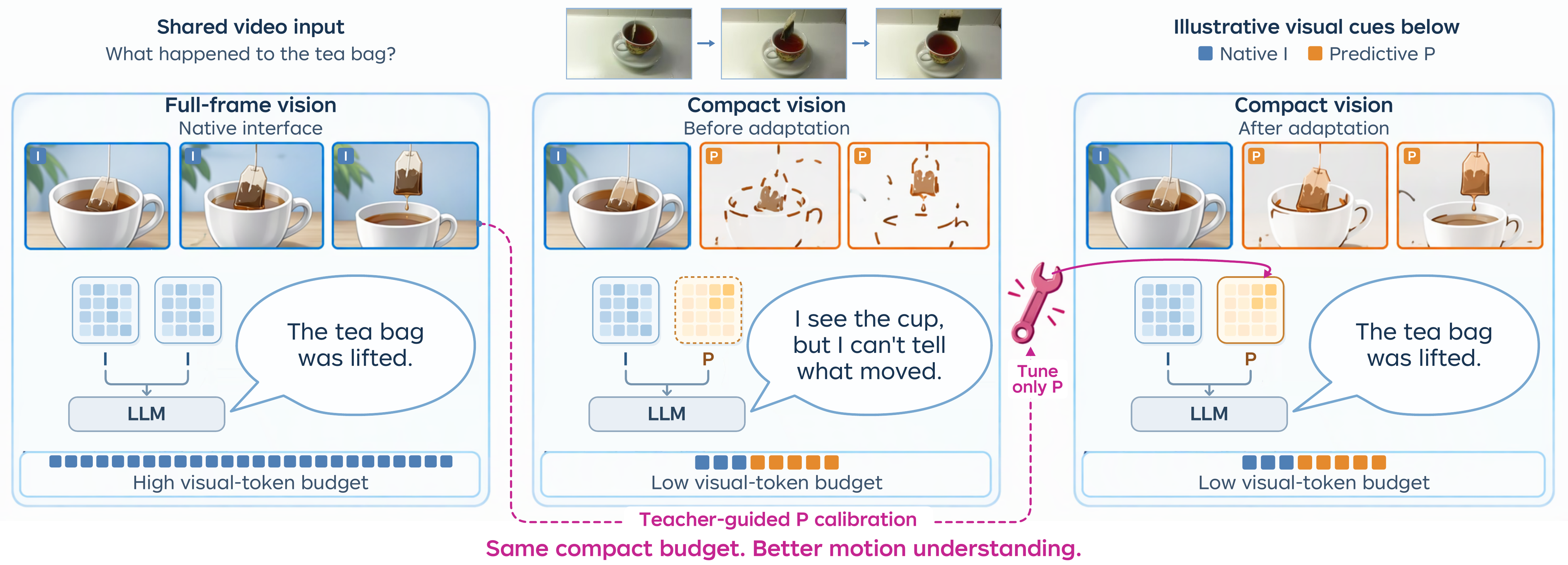}
\caption{Conceptual illustration of JoyInside-Perception-VL. The same frozen
reader recognizes the action from full-frame input (left) but struggles
with compact I/P input before adaptation (center). Guided by the
full-frame teacher, training updates only the predictive visual branch,
allowing the reader to recognize the action again at the same compact
token budget (right). The visual cues and responses are illustrative.}
\label{fig:overview}
\end{figure}

We introduce \textbf{JoyInside-Perception-VL}, a video VLM designed to retain
task-relevant temporal information with fewer visual tokens
(Figure~\ref{fig:overview}). Our starting point is a pretrained Qwen3.5-9B model,
which we train as a full-frame teacher using the native visual representation of
every sampled frame. We first perform supervised fine-tuning (SFT) for video
question answering, followed by group relative policy optimization (GRPO). The
GRPO rewards account for answer correctness and visual grounding. The student
inherits the teacher's native visual pathway and language model. We partition
the sampled frames into groups of pictures (GOPs), each beginning with an I
frame. The placement of I frames is guided by the cost of predicting
each frame from its predecessor. The student retains native visual tokens for
I frames and uses a predictive encoder (P-tokenizer) to encode motion and
prediction residuals for P frames. During codec adaptation, we train only the
P-tokenizer by propagating gradients through the frozen backbone.

Following full-frame teacher training, we adapt the P-tokenizer through two
stages of self-distillation. In Stage~A, for each predictive frame, we match the
student's final-layer state at the visual end token to the state at the
corresponding frame boundary under full-frame input. With causal attention, the
state at this boundary reflects the visual context up to and including that
frame, providing a training target without question--answer annotations. In
Stage~B, we continue from the P-tokenizer learned in Stage~A and combine
cross-entropy on annotated answers with distillation of the full-frame teacher's
next-token distributions. For distillation, we condition both models on the same
response prefixes. We gradually include prefixes sampled from the student,
extending the teacher's supervision to contexts that arise during student
generation.

We compare JoyInside-Perception-VL with its full-frame teacher on the same sampled
frames across nine benchmarks spanning long-video, temporal, and general video
understanding. A separate evaluation on 1,200 examples compares predictive coding
with resolution reduction, uniform frame subsampling, and spatial pooling under a
shared per-example visual-token cap. To test whether predictive tokens carry
task-relevant temporal information, we replace them with tokens from another video
while holding reference frames and token count fixed. We measure the effect
separately for motion-dependent questions and questions answerable from a single
frame.

\noindent\textbf{Contributions}
\begin{itemize}[leftmargin=*,nosep]
\item We introduce JoyInside-Perception-VL, a video VLM that retains the
full-frame teacher's frozen backbone and combines native visual tokens for
reference frames with compact motion--residual tokens for predictive frames.
\item We develop a two-stage self-distillation procedure that updates only the
P-tokenizer. We first align hidden states at corresponding frame boundaries
without question--answer annotations. We then combine next-token distillation
from the full-frame teacher with cross-entropy on annotated answers.
\item We evaluate performance retention against the full-frame teacher on the
same sampled frames and compare compression methods under a shared per-example
visual-token cap. We replace P tokens with those from another video while
holding reference frames and token count fixed to test the contribution of
predictive content to motion-dependent question answering.
\end{itemize}

\section{Related Work}

\paragraph{Visual token reduction for video understanding.}
Video VLMs can use the instruction and the similarity between frames to
determine which visual information to retain.
LongVU removes visually similar frames and uses the text query and dependencies
between the remaining frames to guide feature selection~\citep{shen2025longvu}.
HICom conditions compression on the instruction both within local groups of
visual tokens and across the video~\citep{hicom2025}. FrameFusion merges
similar tokens across adjacent frames before pruning tokens by
importance~\citep{framefusion2025}. FlashVID selects representative tokens
based on attention and diversity, then merges related tokens across space and
time using a tree structure~\citep{fan2026flashvid}. Visual Token Coding
estimates token redundancy from frame prediction residuals~\citep{fang2026vtc}.
For streaming video, STC reuses cached features from similar frames during
visual encoding and prunes tokens before language-model prefill~\citep{wang2026stc}.

\paragraph{Codec-based video representations.}
CoViAR showed that I-frame appearance, motion vectors, and prediction
residuals can support action recognition in compressed video~\citep{wu2018coviar}.
Codec signals can also guide the selection of RGB patches for visual encoding.
OneVision-Encoder uses motion and residuals to select patches while preserving
their spatiotemporal positions~\citep{tang2026onevisionencoder}. For streaming
video, Mage-VL encodes all patches in I frames and selected patches in
P frames~\citep{yang2026mage}. Other methods encode temporal changes directly.
Video-LaVIT uses separate tokenizers for keyframe appearance and inter-frame
motion during video-language pretraining~\citep{jin2024videolavit}.
ReMoRa combines refined motion vectors with I-frame features for long-video
understanding~\citep{yashima2026remora}. CoPE-VideoLM interleaves reference-frame
embeddings with tokens derived from motion vectors and residuals in the
compressed bitstream~\citep{cope2026}. AdaCodec estimates motion between sampled
RGB frames and encodes the resulting motion vectors and residuals as compact
P tokens~\citep{hou2026adacodec}. JoyAI-VL-Interaction describes this I/P
representation as an optional extension for streaming
inference~\citep{yao2026joyaiinteraction}. We adopt AdaCodec's representation
for the student.

\paragraph{Training with compressed visual inputs.}
Methods for learning compressed visual representations differ in both their
source of supervision and the parameters they update. CoPE-VideoLM aligns its
change representations with image-encoder embeddings before end-to-end
fine-tuning~\citep{cope2026}.
AdaCodec and RESUME use visual features to supervise a predictive encoder and
a recurrent state update, respectively, and keep these modules frozen during
language-model adaptation~\citep{hou2026adacodec,resume2026}. VoCo-LLaMA masks
direct attention from text tokens to the original visual tokens so that visual
information reaches the text through learned compression tokens~\citep{voco2024}.
With the backbone frozen, CRAFT trains a token merger on captions and
question--answer pairs~\citep{craft2026}, and Foveated Compression trains a
spatial merger to match the model's predictions on full-resolution
images~\citep{foveated2026}. Token-Budget Distillation keeps
the FlashVID compressor fixed and uses full-token teacher predictions and task
labels to train LoRA adapters~\citep{tbd2026}. We freeze the student's backbone
and train only the P-tokenizer, first by aligning hidden states at predictive-frame
boundaries and then by distilling the full-frame teacher's next-token
distributions. For response distillation, we use prefixes from both annotated
and student-generated responses, following generalized knowledge
distillation~\citep{agarwal2024gkd}.

\section{Method}
\label{sec:method}

We first train a full-frame teacher for video question answering. We then
freeze its backbone and train the predictive encoder (P-tokenizer) of
JoyInside-Perception-VL in two stages. Stage~A aligns the student's hidden
states with those of the teacher at the end of each predictive frame.
Stage~B refines the same encoder through next-token distillation from the
teacher and supervised training on annotated answers.

\subsection{Overall Framework}
\label{sec:adapt}
\label{sec:repr} 

We initialize the teacher from a pretrained VLM and retain the native visual
tokens for every sampled frame. During supervised fine-tuning (SFT), we
update the language model and freeze the image encoder and spatial merger.
We then train the teacher using group relative policy optimization (GRPO)
with rewards for answer correctness and visual grounding. The image encoder
is trainable during GRPO (Appendix~\ref{app:teacher}).

\begin{figure}[!t]
\centering
\includegraphics[
  width=\linewidth,
  height=0.80\textheight,
  keepaspectratio
]{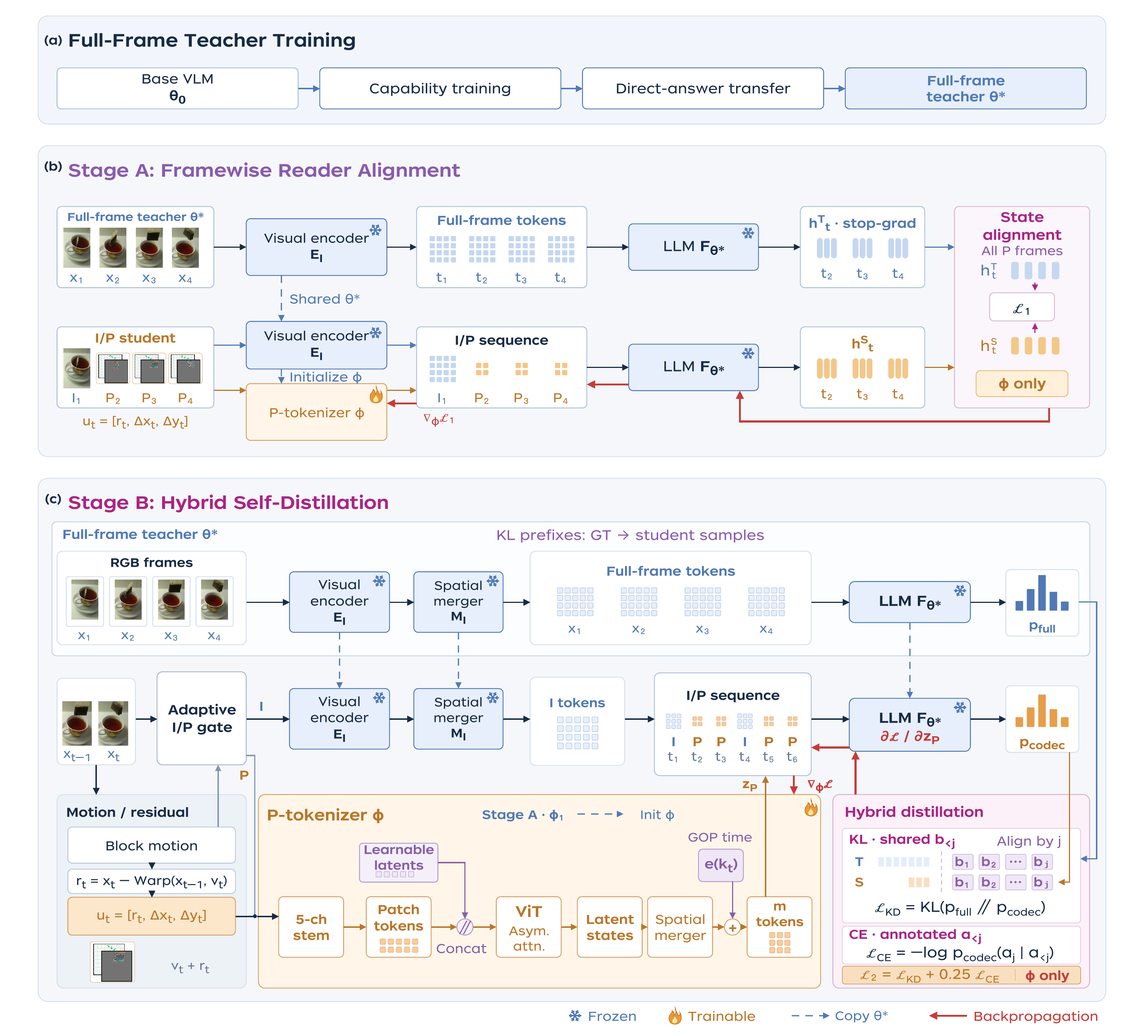}
\caption{Training procedure for JoyInside-Perception-VL.
(a) We train the full-frame teacher using SFT followed by GRPO.
(b) Stage~A aligns the teacher's and student's final-layer hidden states
at the visual end tokens of corresponding frames.
(c) Stage~B refines the Stage~A P-tokenizer through next-token distillation
and cross-entropy on annotated answers.
Both distillation stages update only the P-tokenizer, with gradients
propagating through the frozen student backbone.}
\label{fig:training}
\end{figure}

The teacher and the student share the parameters $\theta^{\star}$ of the selected
post-GRPO checkpoint, including the image encoder $E_I$, the native spatial
merger $M_I$, the language model, its token embeddings, and its output head.
We freeze these parameters throughout codec adaptation and update only the
student's P-tokenizer $E_P(\cdot;\phi)$. Its parameters $\phi$ include the
encoder and merger weights, learnable latent tokens, and temporal embeddings.
We initialize compatible weights from the teacher's image encoder and set
the input kernels for the additional motion channels to zero.
Figure~\ref{fig:training} summarizes the training procedure.

\paragraph{Predictive video tokenization.}
Let $X=(x_1,\ldots,x_T)$ denote the sampled frames in temporal order.
Following AdaCodec~\citep{hou2026adacodec}, we partition $X$ into groups
of pictures (GOPs). Each GOP begins
with a reference (I) frame, which retains its native visual tokens. Any
subsequent frames in the group are predictive (P) frames, represented by
compact tokens encoding motion and prediction residuals.
The first frame $x_1$ starts a GOP. For $t>1$, let $\ell_{t,i}$ denote the
cost of the selected match for block $i$ of $x_t$ in the preceding sampled
frame $x_{t-1}$. The frame-selection rule $g$ starts a new GOP at $x_t$ if
the total matching cost $C_t=\sum_i\ell_{t,i}$ exceeds a threshold $\gamma$
or the current GOP already contains $K_{\max}$ P frames. Otherwise, $x_t$
is a P frame.

For each P frame, we use the block motion field $v_t$ to warp $x_{t-1}$
into the coordinate system of $x_t$. We concatenate the signed RGB
residual $r_t$ with two normalized displacement maps to form the
five-channel P-tokenizer input $u_t$, defined by

\begin{equation}
r_t=x_t-\mathrm{Warp}(x_{t-1},v_t),\qquad
u_t=[r_t,\Delta x_t,\Delta y_t]\in\mathbb R^{H\times W\times 5}.
\label{eq:motion}
\end{equation}

Here $H$ and $W$ denote the frame height and width. We broadcast each
block's normalized horizontal and vertical displacements over its pixels
to obtain $\Delta x_t$ and $\Delta y_t$, respectively. Brackets denote
concatenation along the channel dimension.
Let $\mathcal I(X)$ and $\mathcal P(X)$ be the I- and P-frame index sets
selected by $g$, and let $k_t$ index a P frame within its GOP. The student
encodes frame $t$ as

\begin{equation}
z_t=
\begin{cases}
M_I(E_I(x_t)), & t\in\mathcal I(X),\\
E_P(u_t,k_t;\phi), & t\in\mathcal P(X).
\end{cases}
\label{eq:visual}
\end{equation}

The student uses the teacher's resolution-adaptive preprocessing, which
preserves aspect ratio and uses a common spatial grid for all frames in a
window. This grid determines the native token count $N_I(t)$ for an I frame.
For a P frame, the P-tokenizer aggregates motion and residual features using learnable latent
tokens and its internal merger to produce a fixed number $m$ of tokens.
I and P blocks therefore have shapes $N_I(t)\times d_{\mathrm{in}}$ and
$m\times d_{\mathrm{in}}$, respectively, where $d_{\mathrm{in}}$ is the
language model's input embedding dimension.

We write $V_I(X)$ for the teacher's full-frame representation and
$V_{IP}(X;\phi,g,m)$ for the student's I/P representation. Both encode
the same frames in the same order and preserve the placement of text
relative to the frames. Each uses positional metadata appropriate to its
visual token sequence. The backbone, selection rule
$g$, and token budget $m$ remain fixed throughout adaptation. In inference,
the student conditions on $V_{IP}$ and on the textual context
$c=(\mathbf{t},q,h)$, comprising frame timestamps, the task request, and
any dialogue history, to generate a response $y=(y_1,\ldots,y_J)$.

\subsection{Stage A: Framewise Hidden-State Alignment}
\label{sec:readout}

In Stage~A, we match the student's hidden state in the final-layer at the visual
end token of each P frame with the teacher's state at the corresponding
frame boundary under full-frame input.
We construct $\mathcal D_A$ from distinct multi-frame windows that contain
at least one P frame. We remove questions, annotated answers, and dialogue
history. The teacher receives $V_I(X)$ and the student receives
$V_{IP}(X;\phi,g,m)$, both with the same fixed prompt formatting $c_A$.

The native visual boundary tokens delimit each frame. Let $e_t^T$ and
$e_t^S$ denote the positions of frame $t$'s visual end token in the teacher
and student sequences, respectively. Let $H_{\theta^{\star}}$ return the
 final normalized hidden states of the frozen backbone. For each
$t\in\mathcal P(X)$, the teacher and student readouts are given by

\begin{equation}
h_t^T=[H_{\theta^{\star}}(V_I(X),c_A)]_{e_t^T},
\label{eq:readout_teacher}
\end{equation}

\begin{equation}
h_t^S(\phi)=[H_{\theta^{\star}}(V_{IP}(X;\phi,g,m),c_A)]_{e_t^S}.
\label{eq:readout_student}
\end{equation}

Compression can shift the absolute token positions, so we pair the two
readouts by frame identity. With causal attention, each readout depends on
the visual prefix through frame $t$ and the preceding prompt formatting.

For hidden states of dimension $d$, we define the alignment loss at frame
$t$ as

\begin{equation}
d_t=1-\cos(h_t^S,h_t^T)+\frac{\beta}{d}\sum_{r=1}^{d}\mathrm{SmoothL1}_{\delta}\!\left(\frac{h_{t,r}^S-h_{t,r}^T}{s}\right).
\label{eq:readout_distance}
\end{equation}

The cosine term aligns the directions of the two states. The smooth L1
term penalizes differences between their components, with weight $\beta$
and transition parameter $\delta$. We estimate the scale $s$ as the
root-mean-square value of the teacher's boundary-state components on a set
of training windows and hold it fixed throughout alignment. We use
$\beta=0.1$ and $\delta=1$ in the main configuration.

Averaging first over P frames within each window and then over windows
gives the Stage~A objective

\begin{equation}
\mathcal L_A(\phi)=\mathbb E_{X\sim\mathcal D_A}\!\left[\frac{1}{|\mathcal P(X)|}\sum_{t\in\mathcal P(X)}d_t\right],\qquad\theta=\theta^{\star}.
\label{eq:stage_a}
\end{equation}

We treat the teacher readouts as fixed targets and backpropagate through
the student's frozen backbone to the P-tokenizer. Because the frame-boundary
states provide all supervision at this stage, training does not require the
vocabulary head. We denote the P-tokenizer parameters
at the selected Stage~A checkpoint by $\phi_A$.

\subsection{Stage B: Hybrid Response Distillation}
\label{sec:distill}

Stage~B extends supervision from individual frame boundaries to the model's
response to a task. We initialize the P-tokenizer with $\phi_A$ and train
it with a new optimizer. Each example $(X,c,a)\in\mathcal D_B$ contains the sampled
frames, the task context, and an annotated response $a$. For distillation,
we use a complete response sequence $b$, either the annotated response or
a response sampled from the current student. Given the same prefix
$b_{<j}$, the teacher and student next-token distributions at position $j$ are

\begin{equation}
p_{\mathrm{full}}(\cdot\mid X,c,b_{<j})=F_{\theta^{\star}}(V_I(X),c,b_{<j}),
\label{eq:pfull}
\end{equation}

\begin{equation}
p_{\mathrm{IP}}(\cdot\mid X,c,b_{<j};\phi)=F_{\theta^{\star}}(V_{IP}(X;\phi,g,m),c,b_{<j}).
\label{eq:pcodec}
\end{equation}

Here $F_{\theta^{\star}}$ returns a distribution over the vocabulary. The
two visual representations can yield different prompt lengths, so we align
predictions by token index within the final response. Earlier dialogue
turns remain part of the context $c$.

For vocabulary logits $l$ and temperature $\tau$, write
$p^{\tau}=\mathrm{softmax}(l/\tau)$. We average the forward
Kullback--Leibler (KL) divergence from the teacher to the student over
valid response positions in $b$ to obtain the knowledge distillation loss

\begin{equation}
\begin{aligned}\mathcal L_{\mathrm{KD}}(b)&=\frac{\tau^2}{Z_b}\sum_j s_j^b\,\mathrm{KL}\!\left(p_{\mathrm{full}}^{\tau}(\cdot\mid b_{<j})\middle\|p_{\mathrm{IP}}^{\tau}(\cdot\mid b_{<j})\right),\\Z_b&=\sum_j s_j^b.\end{aligned}
\label{eq:kd}
\end{equation}

The binary mask $s_j^b$ selects valid response tokens, and $Z_b$ counts
them. At each position, we compute the KL divergence over the full
vocabulary. Equation~\eqref{eq:kd} suppresses the common inputs $(X,c)$
and the dependence of the student distribution on $\phi$. The factor $\tau^2$
compensates for the effect of temperature scaling on the distillation
gradient. On the annotated response $a$, we minimize the student's
cross-entropy loss

\begin{equation}
\mathcal L_{\mathrm{CE}}(a)=-\frac{1}{Z_a}\sum_j s_j^a\log p_{\mathrm{IP}}(a_j\mid X,c,a_{<j};\phi),\qquad Z_a=\sum_j s_j^a.
\label{eq:ce}
\end{equation}

Both masks exclude prompt and padding tokens and include the end-of-response
token when present. When $b$ is sampled, its length may differ from that
of $a$. We therefore normalize each loss by the number of valid tokens in
its own sequence before averaging the per-example losses over the minibatch.

Let $\pi_{\phi_k}^{\mathrm{roll}}(\cdot\mid X,c)$ denote the distribution
over complete responses obtained by sampling autoregressively from the
student at update $k$. We use the annotated response for distillation with
probability $1-\alpha_k$ and sample from this distribution with probability
$\alpha_k$. The sampling policy and the sampled tokens are held fixed when
computing the gradient. This gives the mixture distribution $\rho_k$ and
the Stage~B objective

\begin{equation}
\begin{aligned}
\rho_k(\cdot\mid X,c,a)
  &= (1-\alpha_k)\delta_a
     +\alpha_k\pi_{\phi_k}^{\mathrm{roll}}(\cdot\mid X,c),\\
\mathcal L_B^{(k)}(\phi)
  &= \mathbb E_{(X,c,a)\sim\mathcal D_B}\!\left[
     \lambda_{\mathrm{KD}}\mathbb E_{b\sim\rho_k}\mathcal L_{\mathrm{KD}}(b)
     +\lambda_{\mathrm{CE}}\mathcal L_{\mathrm{CE}}(a)\right],\\
\phi_{B,0}&=\phi_A,\qquad\theta=\theta^{\star}.
\end{aligned}
\label{eq:objective}
\end{equation}

Here $\delta_a$ denotes a point mass at the annotated response. Only the
distillation term uses the sampled sequence $b$. The cross-entropy term
always uses $a$. In the main
configuration, $\alpha_k$ starts at zero and gradually increases to 50\%.
We use $\tau=2$, $\lambda_{\mathrm{KD}}=1$, and $\lambda_{\mathrm{CE}}=0.25$.

In both stages, the frozen student backbone propagates gradients to the
P-tokenizer. Let $z_P$ denote the predictive tokens and $o$ the student
outputs used for supervision, namely the frame-boundary states in Stage~A
and the vocabulary logits in Stage~B. With the teacher targets held fixed,
the chain rule gives

\begin{equation}
\nabla_{\phi}\mathcal L=\left(\frac{\partial z_P}{\partial\phi}\right)^{\top}\left(\frac{\partial o}{\partial z_P}\right)^{\top}\nabla_o\mathcal L.
\label{eq:grad}
\end{equation}

The derivative $\partial o/\partial z_P$ is computed through the frozen
backbone, and the optimizer updates only $\phi$. Algorithm~\ref{alg:hybrid}
summarizes both stages. Appendix~\ref{app:codec-training} describes how
we select the checkpoint for each stage.

\begin{algorithm}[t]
\caption{Two-stage self-distillation of the P-tokenizer}
\label{alg:hybrid}
\small
\begin{algorithmic}[1]
\Require frozen full-frame teacher $\theta^{\star}$, datasets $\mathcal D_A,\mathcal D_B$,
 frame-selection rule $g$, P-token budget $m$, loss coefficients, student-sampling
 schedule $\{\alpha_k\}$, rollout settings, and stage lengths $K_A,K_B$
\Ensure trained P-tokenizer parameters $\phi_B$
\State Initialize the student with frozen backbone $\theta^{\star}$ and copy compatible image-encoder weights into $\phi$
\State Estimate the teacher-state scale $s$ on training windows and hold it fixed
\For{$k=1,\ldots,K_A$}
  \State Sample valid question-free windows from $\mathcal D_A$
  \ForAll{windows $X$ in the minibatch}
    \State Construct full-frame and I/P inputs with the same prompt formatting $c_A$
    \State Compute fixed teacher targets $h_t^T$ and differentiable student states $h_t^S$
    \State Match readouts by frame identity and compute $d_t$ \Comment{Eq.~\eqref{eq:readout_distance}}
    \State Average $d_t$ over P frames in the window
  \EndFor
  \State Average the window losses and backpropagate through the backbone to update $\phi$
\EndFor
\State Load the selected Stage~A weights $\phi_A$, set $\phi\gets\phi_A$, and start a new optimizer
\For{$k=1,\ldots,K_B$}
  \State Set $\phi_k\gets\phi$ for the student rollout
  \State Sample a minibatch of $(X,c,a)$ from $\mathcal D_B$
  \ForAll{samples in the minibatch}
    \State Construct full-frame and I/P inputs from the same $(X,c)$
    \If{the annotated response is selected with probability $1-\alpha_k$}
      \State $b\gets a$
    \Else
      \State Sample $b$ from $\pi_{\phi_k}^{\mathrm{roll}}(\cdot\mid X,c)$ without tracking gradients
    \EndIf
    \State Score $b$ with both branches, treating the teacher predictions as fixed targets
    \State Align response positions and compute the full-vocabulary KL on $b$ \Comment{Eq.~\eqref{eq:kd}}
    \State Compute CE on $a$, reusing the student predictions if $b=a$ \Comment{Eq.~\eqref{eq:ce}}
    \State Combine the separately normalized KD and CE losses \Comment{Eq.~\eqref{eq:objective}}
  \EndFor
  \State Average the per-example losses and backpropagate through the backbone to update $\phi$
\EndFor
\State \Return the weights $\phi_B$ of the selected Stage~B checkpoint
\end{algorithmic}
\end{algorithm}

\FloatBarrier
\section{Experiments}
\label{sec:exp}

We first track the student's video question-answering accuracy during both
stages of P-tokenizer training. We then compare
JoyInside-Perception-VL-9B with its full-frame teacher on nine video
understanding benchmarks and report published scores for other 8B--9B VLMs.
We also measure single-GPU inference efficiency and compare compression
methods under a shared per-example visual-token cap. Finally, we test how
interventions on P tokens affect performance on motion-dependent tasks.

\subsection{Experimental Setup}
\label{sec:setup}

\paragraph{Models and baselines.}
We initialize the full-frame teacher from Qwen3.5-9B and train it using SFT
followed by GRPO (Appendix~\ref{app:teacher}). JoyInside-Perception-VL-9B
uses the teacher's post-GRPO checkpoint as its frozen backbone throughout
codec adaptation. The three compression baselines in
Section~\ref{sec:compression} use the same frozen checkpoint.
For comparison with other 8B--9B VLMs, we use published scores for
Qwen3-VL-8B, InternVL3.5-8B, Keye-VL-1.5-8B, GLM-4.1V-9B,
MiniCPM-V-4.5-8B, Eagle2.5-8B, PLM-8B, and Molmo2-8B.
AdaCodec~\citep{hou2026adacodec}, built on Qwen3-VL-8B, provides a
predictive-coding baseline.

\paragraph{Datasets.}
The nine public benchmarks cover long-video understanding (MLVU,
LongVideoBench, and LVBench), temporal understanding (TempCompass,
MotionBench, and TOMATO), and general video understanding (Video-MME,
MVBench, and NExT-QA). We report Video-MME results separately for
the settings with and without subtitles.

\paragraph{Evaluation metrics.}
We track validation losses and weighted answer accuracy during codec
adaptation. We report accuracy on the public benchmarks and both weighted
and strict accuracy for the QA examples in the compression and P-token
evaluations. For Jester, we report classification accuracy and Macro-F1.
For each P-token intervention, we report the drop in weighted accuracy
relative to unmodified I/P input (N0), in percentage points. Efficiency
metrics include visual-token count, request throughput, median time to
first token (TTFT), and peak allocated GPU memory.

\subsection{Codec Training Dynamics}
\label{sec:codec-training-dynamics}

In Stage~A, we train the P-tokenizer to match the full-frame teacher's
readouts at corresponding frame boundaries without question--answer
annotations. In Stage~B, we initialize the P-tokenizer from the selected
Stage~A checkpoint and combine next-token distillation on reference and
student-generated prefixes with cross-entropy on annotated answers.
Only the P-tokenizer is updated in either stage. Because the training
objective changes between stages, we report changes relative to the start
of each stage. Appendix~\ref{app:codec-training} describes the data,
optimization settings, and checkpoint selection.

\begin{figure}[H]
\centering
\begin{subfigure}[t]{0.48\textwidth}
\centering
\includegraphics[width=\linewidth]{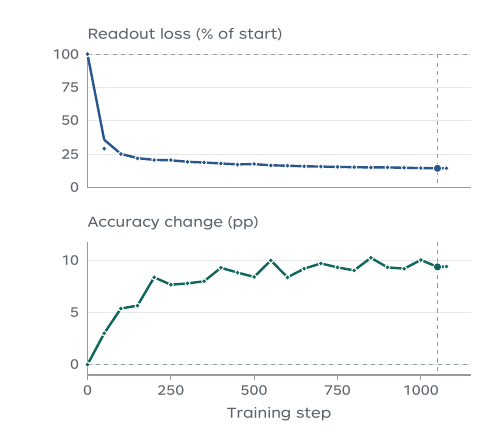}
\subcaption{Stage A: Framewise Hidden-State Alignment}
\label{fig:stage-a-dynamics}
\end{subfigure}\hfill
\begin{subfigure}[t]{0.48\textwidth}
\centering
\includegraphics[width=\linewidth]{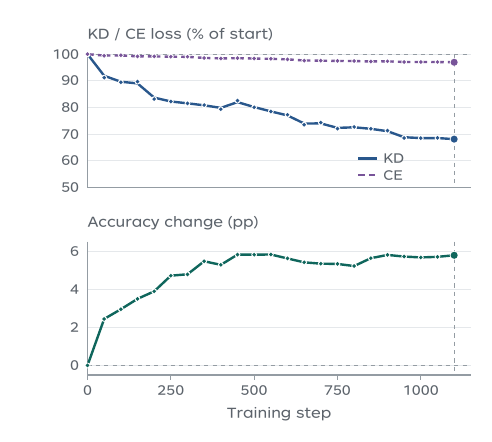}
\subcaption{Stage B: Hybrid Response Distillation}
\label{fig:stage-b-dynamics}
\end{subfigure}
\caption{Codec training dynamics. Upper panels show validation losses as
percentages of their initial values within each stage. The Stage~A loss is
evaluated on 1,121 distinct video windows. Markers show measured losses,
and lines show smoothed values. Lower panels show changes in weighted
accuracy on 1,200 video QA examples, in percentage points relative to the
start of each stage, with separate vertical scales. Stage~B accuracy is
plotted as a nine-point moving average. Vertical dashed lines mark the
selected checkpoints.}
\label{fig:codec-training-dynamics}
\end{figure}

Figure~\ref{fig:codec-training-dynamics} shows validation losses alongside
weighted answer accuracy. We evaluate Stage~A readout alignment on 1,121
unique video windows. In both stages, we also generate answers by greedy
decoding on the same 1,200 video QA development examples. A text-only judge
compares each generated answer with its reference and assigns a score of 1
for a fully correct answer, 0.5 for a partially correct answer, and 0 for
an incorrect answer. Weighted accuracy is the mean of these scores.

\paragraph{Readout alignment in Stage~A.}
We measure alignment at the visual end positions of the  corresponding
predictive frames, averaging the loss first over predictive frames within
each window and then over windows. From initialization to the selected
checkpoint at step 1,050, the validation loss decreases from 0.32592 to
0.04693. Over the same interval, weighted answer accuracy increases from
60.71\% to 70.08\%, a gain of approximately 9.4 percentage points with
frame-level supervision alone. Most of this gain occurs early in the training,
with accuracy fluctuating at later checkpoints.

\paragraph{Hybrid distillation in Stage~B.}
For validation, we computed the knowledge distillation (KD) loss and the
unweighted cross-entropy (CE) loss on reference-answer prefixes. From
initialization to the selected checkpoint at step 1,100, the KD loss
decreases from 0.09505 to 0.06476 and the CE loss from 0.88323 to
0.85642, and at that checkpoint, the nine-point moving average of weighted answer
accuracy reaches 75.87\%, 5.79 percentage points above the Stage~B
baseline of 70.08\%.

\subsection{Evaluation on Video Understanding Benchmarks}
\label{sec:video-understanding}
Table~\ref{tab:video-understanding} compares JoyInside-Perception-VL-9B
with its full-frame teacher on nine video understanding benchmarks.
Both models receive the same sampled frames and share the same backbone
weights. For P frames, the student replaces the teacher's native visual
tokens with the output of its trained P-tokenizer.

\begin{table}[H]
\centering
\captionsetup{font=footnotesize}
\renewcommand{\bffont}{\fontsize{8}{10}\selectfont}
\ifdefined\rowcolor
  \definecolor{codecmodelrow}{rgb}{0.95,0.97,0.99}
  \def\codecmodelrowshade{\rowcolor{codecmodelrow}}
\else
  \let\codecmodelrowshade\relax
\fi
\caption{Video understanding accuracy (\%) for JoyInside-Perception-VL-9B,
its full-frame teacher, and external VLMs. For external models, the two
Video-MME columns follow Table~2 of Molmo2~\citep{clark2026molmo2}. The
other benchmark scores for external models follow Table~2 of
AdaCodec~\citep{hou2026adacodec}. The AdaCodec row uses one seventh of
the visual-token budget of its Qwen3-VL-8B baseline. Among the 8B--9B
open-source models and our models, bold and underlining mark the highest
and second-highest distinct scores in each column, respectively. Ties are
determined at the displayed precision of one decimal place. Closed-source
models are shown for reference.}
\label{tab:video-understanding}
\normalfont\rmfamily\fontsize{8}{10}\selectfont
\setlength{\tabcolsep}{1.5pt}
\renewcommand{\arraystretch}{1.15}
\resizebox{\linewidth}{!}{%
\begin{tabular}{@{}l*{10}{r}@{}}
\toprule
 & \multicolumn{3}{c}{Long-video} & \multicolumn{3}{c}{Temporal} & \multicolumn{4}{c}{General} \\
\cmidrule(lr){2-4}\cmidrule(lr){5-7}\cmidrule(lr){8-11}
Model & \multicolumn{1}{c}{\shortstack[c]{MLVU\\(test MCQ)}} & \multicolumn{1}{c}{\shortstack[c]{LongVideo\\Bench}} & \multicolumn{1}{c}{LVBench} & \multicolumn{1}{c}{\shortstack[c]{Temp\\Compass}} & \multicolumn{1}{c}{\shortstack[c]{Motion\\Bench}} & \multicolumn{1}{c}{TOMATO} & \multicolumn{2}{c}{Video-MME} & \multicolumn{1}{c}{MVBench} & \multicolumn{1}{c}{NExT-QA} \\
\cmidrule(lr){8-9}
 &  &  &  &  &  &  & \multicolumn{1}{c}{w/o sub.} & \multicolumn{1}{c}{w/ sub.} & & \\
\midrule
\multicolumn{11}{@{}l}{\textit{Closed-source reference models}} \\
\addlinespace[2pt]
GPT-5 & 77.7 & 72.6 & 65.2 & 80.4 & 65.4 & 53.0 & 83.3 & 86.9 & 74.1 & 86.3 \\
GPT-5 mini & 69.1 & 69.7 & 54.7 & 74.9 & 59.9 & 44.1 & 77.3 & 82.3 & 66.5 & 83.2 \\
Gemini 3 Pro & 75.7 & 75.9 & 77.0 & 82.8 & 62.6 & 48.3 & 88.6 & 87.5 & 70.4 & 84.3 \\
Gemini 2.5 Pro & 81.5 & 76.8 & 75.7 & 81.9 & 62.0 & 48.6 & 87.8 & 87.8 & 70.6 & 85.3 \\
Gemini 2.5 Flash & 75.1 & 73.1 & 64.9 & 80.2 & 59.3 & 39.1 & 84.2 & 84.2 & 67.0 & 81.8 \\
Claude Sonnet 4.5 & 64.0 & 65.1 & 50.5 & 72.8 & 58.5 & 39.6 & 74.2 & 80.5 & 62.1 & 79.2 \\
\midrule
\multicolumn{11}{@{}l}{\textit{Open-source models (8B--9B)}} \\
\addlinespace[2pt]
InternVL3.5-8B & 53.2 & 62.1 & 43.4 & 70.3 & 56.6 & 24.6 & 66.0 & 68.6 & 72.1 & 81.7 \\
Keye-VL-1.5-8B & 53.8 & 66.0 & 42.8 & 75.5 & 55.1 & 33.0 & 73.0 & 76.2 & 56.9 & 75.8 \\
GLM-4.1V-9B & 56.6 & 65.7 & 44.0 & 72.3 & 59.0 & 30.0 & 68.2 & 75.6 & 68.4 & 81.3 \\
MiniCPM-V-4.5-8B & 60.6 & 63.9 & 50.4 & 72.7 & 59.7 & 29.8 & 67.9 & 73.5 & 60.5 & 78.8 \\
Eagle2.5-8B & 60.4 & 66.4 & 50.9 & 74.4 & 55.7 & 31.0 & 72.4 & 75.7 & 74.8 & 85.0 \\
PLM-8B & 52.6 & 56.9 & 44.5 & 72.7 & \underline{61.4} & 33.2 & 58.3 & 65.4 & \underline{77.1} & 84.1 \\
Molmo2-8B & 60.2 & \underline{67.5} & 52.8 & 73.4 & {\jdaffiliationfamily\bfseries\fontsize{8}{10}\selectfont 62.2} & 39.6 & 69.9 & 75.8 & 75.9 & {\jdaffiliationfamily\bfseries\fontsize{8}{10}\selectfont 86.2} \\
Qwen3-VL-8B & 62.2 & 62.4 & 58.0 & 74.3 & 56.9 & 35.7 & 71.4 & 75.2 & 68.7 & 83.4 \\
AdaCodec ($1/7$) & 62.7 & 63.2 & 58.2 & \underline{75.8} & 58.8 & 39.8 & \textemdash{} & \textemdash{} & 75.3 & 83.1 \\
\midrule
\multicolumn{11}{@{}l}{\textit{Our models}} \\
\addlinespace[2pt]
\codecmodelrowshade
Full-frame teacher & {\jdaffiliationfamily\bfseries\fontsize{8}{10}\selectfont 66.2} & {\jdaffiliationfamily\bfseries\fontsize{8}{10}\selectfont 68.7} & {\jdaffiliationfamily\bfseries\fontsize{8}{10}\selectfont 59.3} & {\jdaffiliationfamily\bfseries\fontsize{8}{10}\selectfont 76.8} & 61.1 & {\jdaffiliationfamily\bfseries\fontsize{8}{10}\selectfont 40.9} & {\jdaffiliationfamily\bfseries\fontsize{8}{10}\selectfont 76.4} & {\jdaffiliationfamily\bfseries\fontsize{8}{10}\selectfont 78.3} & {\jdaffiliationfamily\bfseries\fontsize{8}{10}\selectfont 77.5} & \underline{85.1} \\
\codecmodelrowshade
JoyInside-Perception-VL-9B & \underline{64.0} & 64.9 & \underline{59.1} & {\jdaffiliationfamily\bfseries\fontsize{8}{10}\selectfont 76.8} & 60.3 & \underline{40.8} & \underline{76.2} & \underline{78.0} & 76.5 & 84.4 \\
\bottomrule
\end{tabular}%
}
\par\vspace{3pt}
\begin{minipage}{\linewidth}
\normalfont\rmfamily\fontsize{8}{10}\selectfont
AdaCodec reports
75.0 without specifying the subtitle setting, so its value is not assigned to
either column.
\end{minipage}
\end{table}

With compact I/P inputs, the student scores within one percentage point
of its full-frame teacher on seven of the nine benchmarks. Both
models achieve 76.8\% on TempCompass. On Video-MME, the student trails
the teacher by 0.2 percentage points without subtitles and 0.3 points with
subtitles. The largest gaps occur on LongVideoBench (3.8 percentage
points) and MLVU (2.2 percentage points).

Across the eight benchmarks other than Video-MME, the student exceeds
AdaCodec's reported accuracy at its $1/7$ setting by 0.9--1.7 percentage
points. On MLVU, LVBench, TempCompass, TOMATO, and both Video-MME
settings, the student's scores also exceed those reported for all external
8B--9B open-source VLMs in the table.

\subsection{Task Performance across Visual Compression Methods}
\label{sec:compression}

\paragraph{Single-GPU inference efficiency.}
We profile JoyInside-Perception-VL-9B (Perception-VL) and its full-frame
teacher separately on a single NVIDIA H200 using identical inputs. We
resample 96 distinct video windows from seven evaluation subsets so that
each window contains 96 frames, preserving the original questions and
source time intervals. For each batch size, we perform one warm-up run
and three timed trials with 64 generated tokens per request.
Figure~\ref{fig:compression-inference-cost} summarizes the measurements.
\par\medskip\noindent
\begin{minipage}{\linewidth}
\captionsetup{type=figure}
\centering
\includegraphics[width=\linewidth]{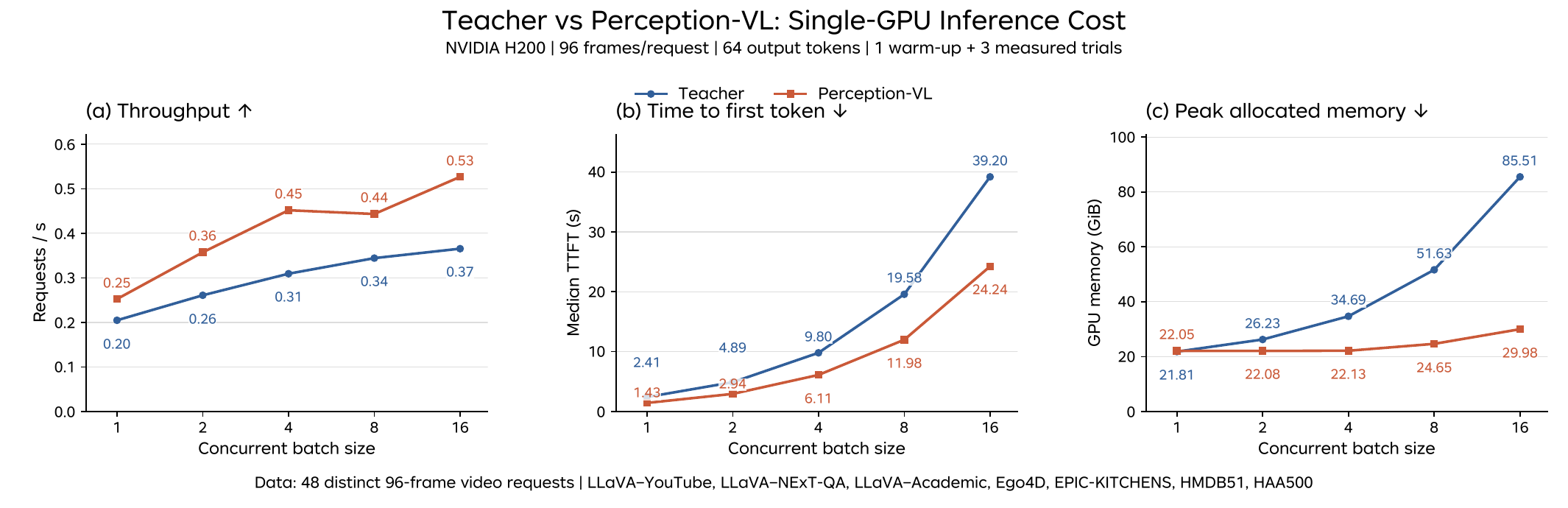}
\caption{Single-GPU inference efficiency with 96 frames per request.
Annotations show pooled request throughput, median time to first token
(TTFT), and peak allocated GPU memory across three trials. Batch timing starts
with sequential input preparation after model loading and ends with
language-model inference. It includes visual encoding and
motion estimation and gating. }
\label{fig:compression-inference-cost}
\end{minipage}
\par\medskip

\paragraph{Inference results.}
At batch size 16, Perception-VL processes 0.53 requests/s, compared with
0.37 requests/s for the full-frame teacher. Median TTFT decreases from
39.20 to 24.24 seconds, and peak allocated GPU memory decreases from 85.51
to 29.98 GiB, corresponding to reductions of 38.2\% and 64.9\%, respectively.

\paragraph{Task performance under a shared visual-token cap.}
We compare Perception-VL with its full-frame teacher and three compression
baselines based on resolution reduction, uniform frame subsampling, and
spatial average pooling. All configurations use the same 9B backbone and are
evaluated on ten subsets of 120 examples each (Table~\ref{tab:main_balanced}).
For each example, the three compression baselines use Perception-VL's
measured visual-token count as an upper bound. Integer frame counts and
spatial grids may leave part of this budget unused.
Appendix~\ref{app:compression_eval} details the evaluation protocol and visual-token accounting.

\paragraph{Compression results.}
Perception-VL achieves aggregate weighted and strict scores of 54.29\% and
51.08\%, respectively, while retaining 15.77\% of the full-frame teacher's
visual tokens, a reduction of 84.23\%. Its aggregate weighted score is
3.04 percentage points above the best compression baseline and 4.29 points
below the full-frame teacher. Across the ten subsets, Perception-VL leads
the compressed methods on six, using classification accuracy for Jester
and weighted accuracy for the other subsets.

\par\medskip\noindent
\begin{minipage}{\linewidth}
\captionsetup{type=table}
\providecommand{\jdaffiliationfamily}{\rmfamily}
\centering
\caption{Task performance (\%) on the 1,200-example compression evaluation.
Header percentages give the dataset-wide ratio of retained visual tokens
$R_{\mathrm{vis}}=\sum_i V_i^{\mathrm{method}}/\sum_i V_i^{\mathrm{full}}$,
where $V_i^{\mathrm{full}}$ is the full-frame teacher's visual-token count
for example $i$. The corresponding token reduction is $1-R_{\mathrm{vis}}$.
Score pairs give weighted and strict judge-based accuracy. For
Jester$^{\dagger}$, the pair gives classification accuracy and Macro-F1,
and both aggregate scores use Jester classification accuracy. Bold marks
the highest score among the compressed methods for each metric, including ties.}
\label{tab:main_balanced}
\normalfont\rmfamily\fontsize{8}{10}\selectfont
\setlength{\tabcolsep}{3pt}
\renewcommand{\arraystretch}{1.15}
\begin{tabular*}{\linewidth}{@{\extracolsep{\fill}}lrrrrrr@{}}
\toprule
Subset & $N$ &
\begin{tabular}[c]{@{}c@{}}Teacher\\{\fontsize{7}{8}\selectfont (100.00\%)}\end{tabular} &
\begin{tabular}[c]{@{}c@{}}Perception-VL\\{\fontsize{7}{8}\selectfont (15.77\%)}\end{tabular} &
\begin{tabular}[c]{@{}c@{}}Resolution\\{\fontsize{7}{8}\selectfont (14.92\%)}\end{tabular} &
\begin{tabular}[c]{@{}c@{}}Subsampling\\{\fontsize{7}{8}\selectfont (13.58\%)}\end{tabular} &
\begin{tabular}[c]{@{}c@{}}Pooling\\{\fontsize{7}{8}\selectfont (15.62\%)}\end{tabular} \\
\midrule
LLaVA--YouTube & 120 & 87.08 / 79.17 & 77.50 / 69.17 & 68.33 / 59.17 & {\jdaffiliationfamily\bfseries\fontsize{8}{10}\selectfont 80.42} / {\jdaffiliationfamily\bfseries\fontsize{8}{10}\selectfont 73.33} & 60.42 / 49.17 \\
Jester$^{\dagger}$ & 120 & 19.17 / 14.45 & {\jdaffiliationfamily\bfseries\fontsize{8}{10}\selectfont 20.00} / {\jdaffiliationfamily\bfseries\fontsize{8}{10}\selectfont 15.96} & 15.83 / 12.60 & 10.00 / 9.81 & 7.50 / 6.24 \\
CLEVRER & 120 & 57.50 / 57.50 & {\jdaffiliationfamily\bfseries\fontsize{8}{10}\selectfont 56.67} / {\jdaffiliationfamily\bfseries\fontsize{8}{10}\selectfont 56.67} & 52.50 / 52.50 & 45.83 / 45.83 & 47.50 / 47.50 \\
HAA500 & 120 & 42.08 / 41.67 & {\jdaffiliationfamily\bfseries\fontsize{8}{10}\selectfont 43.33} / {\jdaffiliationfamily\bfseries\fontsize{8}{10}\selectfont 42.50} & 34.17 / 33.33 & 42.08 / 41.67 & 35.00 / 35.00 \\
HMDB51 & 120 & 46.67 / 46.67 & {\jdaffiliationfamily\bfseries\fontsize{8}{10}\selectfont 39.17} / {\jdaffiliationfamily\bfseries\fontsize{8}{10}\selectfont 39.17} & 35.83 / 35.83 & 29.17 / 29.17 & 31.67 / 31.67 \\
Diving48 & 120 & 85.83 / 77.50 & 78.33 / 68.33 & {\jdaffiliationfamily\bfseries\fontsize{8}{10}\selectfont 79.17} / {\jdaffiliationfamily\bfseries\fontsize{8}{10}\selectfont 70.00} & 67.50 / 51.67 & 72.08 / 60.00 \\
LLaVA--Academic & 120 & 90.42 / 85.83 & 85.42 / 80.00 & 86.67 / 80.83 & {\jdaffiliationfamily\bfseries\fontsize{8}{10}\selectfont 89.17} / {\jdaffiliationfamily\bfseries\fontsize{8}{10}\selectfont 85.00} & 79.17 / 70.83 \\
Ego4D (LLaVA QA) & 120 & 90.42 / 86.67 & 83.75 / 76.67 & 85.42 / 78.33 & {\jdaffiliationfamily\bfseries\fontsize{8}{10}\selectfont 90.42} / {\jdaffiliationfamily\bfseries\fontsize{8}{10}\selectfont 86.67} & 85.00 / 75.83 \\
LLaVA--NExT-QA & 120 & 34.17 / 32.50 & {\jdaffiliationfamily\bfseries\fontsize{8}{10}\selectfont 32.08} / {\jdaffiliationfamily\bfseries\fontsize{8}{10}\selectfont 31.67} & 31.25 / 29.17 & 31.67 / 30.83 & 30.00 / 29.17 \\
EPIC-KITCHENS & 120 & 32.50 / 32.50 & {\jdaffiliationfamily\bfseries\fontsize{8}{10}\selectfont 26.67} / {\jdaffiliationfamily\bfseries\fontsize{8}{10}\selectfont 26.67} & 23.33 / 23.33 & 19.17 / 19.17 & 21.67 / 21.67 \\
\midrule
Mixed aggregate & 1,200 & 58.58 / 55.92 & {\jdaffiliationfamily\bfseries\fontsize{8}{10}\selectfont 54.29} / {\jdaffiliationfamily\bfseries\fontsize{8}{10}\selectfont 51.08} & 51.25 / 47.83 & 50.54 / 47.33 & 47.00 / 42.83 \\
\bottomrule
\end{tabular*}
\end{minipage}
\par\medskip

\subsection{Information Carried by P Tokens}
\label{sec:pinfo}

Table~\ref{tab:pinfo} presents intervention results for the trained
general-purpose model evaluated on the diagnostic set described in
Appendix~\ref{app:pinfo}. The appendix also compares motion-dependent and
static tasks and examines performance before and after codec adaptation.
Because Section~\ref{sec:codec-training-dynamics} uses a separate development
set, direct comparisons of absolute scores are limited to the same evaluation
set.

\paragraph{Use of predictive content.}
We compare normal I/P input (N0) with five interventions on the predictive
channel. The interventions zero the motion and residual inputs (N1), replace
the encoded features with moment-matched Gaussian noise (N2), reverse the order
of predictive updates within each group of pictures (N3), remove the P blocks
(N4), and substitute updates from another video (N5). All conditions share the
same I frames and textual context. The four token-preserving interventions
assess how changes to predictive content affect task performance at a fixed
visual-token count. N4 measures the change in task performance when all P tokens
are removed.

\begin{table}[!htbp]
\centering
\captionsetup{font=footnotesize}
\caption{Predictive-channel interventions on the trained general-purpose model,
measured on the diagnostic set described in Appendix~\ref{app:pinfo}.
Section~\ref{sec:codec-training-dynamics} uses a separate development set.
Drops in weighted score are relative to N0 and computed from unrounded scores.
N4 is the only condition that reduces the visual-token count.}
\label{tab:pinfo}

\normalfont\rmfamily\fontsize{8}{10}\selectfont
\renewcommand{\arraystretch}{1.15}

\begin{tabular}{@{}lrrr@{}}
\toprule
Condition & Weighted & Strict & Drop (pp) \\
\midrule
N0 Normal P & 73.88 & 67.25 & -- \\
N1 Zero update & 69.71 & 62.92 & 4.17 \\
N2 Matched noise & 70.00 & 63.42 & 3.88 \\
N3 GOP reversal & 70.54 & 63.92 & 3.33 \\
N4 Remove P & 68.83 & 62.25 & 5.04 \\
N5 Cross-video P & 66.92 & 59.58 & 6.96 \\
\bottomrule
\end{tabular}
\end{table}

Relative to normal I/P input (N0), the four token-preserving
interventions reduce the weighted score by 3.33--6.96 percentage points.
Removing P blocks (N4) reduces the weighted score by 5.04 percentage points.
Cross-video substitution (N5) produces the largest decrease in both
weighted and strict scores, by 6.96 and 7.67 points, respectively.
The declines under token-preserving interventions indicate that the frozen
backbone uses video-specific information in the learned P tokens to answer
questions.

\section{Discussion and Limitations}
\label{sec:disc}

Freezing the VLM isolates the effect of adapting the P-tokenizer and limits the
student's ability to correct errors inherited from the teacher. Performance gaps
can arise from information loss in the P tokens, constraints imposed by the
frozen reader, or optimization difficulty. A small P-token budget, long
prediction chains, and inaccurate motion estimates can obscure brief events,
small movements, or occluded actions. Adaptive resolution mitigates information
loss from downscaling within the available token budget. When the final frame is
retained as an I frame, the current state is available directly and the P
channel mainly supplies evidence about earlier frames. The interventions in
Section~\ref{sec:pinfo} and Appendix~\ref{app:pinfo} assess the use of predictive
content on the evaluated tasks. Pixel-level recovery and generalization to unseen
queries remain open questions.

Repeated checkpoint selection on the same development split can yield optimistic
scores, and adjacent windows from the same video can yield correlated results.
The throughput and latency measurements depend on preprocessing, motion
estimation, output length, and serving concurrency. Machine-generated answers
require review before use as supervision. Videos containing people are handled
under the deployment's consent and retention rules, which also govern the review
of examples released with the paper.

\section{Conclusion}
We introduced JoyInside-Perception-VL, a codec-based video-language model
that combines native visual tokens for reference frames with compact
predictive tokens. Our two-stage self-distillation procedure updates only the
P-tokenizer while keeping the VLM backbone frozen. It first aligns hidden
states at corresponding frame boundaries, then distills the full-frame
teacher's next-token distributions on shared response prefixes while applying
cross-entropy to annotated answers. The student scores within one percentage
point of the full-frame teacher on seven of nine video understanding
benchmarks. In a separate compression evaluation, it uses 84.23\% fewer
visual tokens than the teacher and achieves higher aggregate task performance
than the compression baselines under a shared per-example visual-token cap.
Substituting predictive updates from another video at a fixed
token count reduces question-answering performance, indicating that the frozen
backbone uses video-specific information carried by the learned predictive tokens.

\bibliographystyle{unsrtnat}
\bibliography{references}

\clearpage
\beginappendix
\begingroup
\normalsize
\renewcommand{\arraystretch}{1.1}

\section{Teacher Preparation}
\label{app:teacher}

\paragraph{Training data.}
We initialize the general-purpose full-frame teacher from Qwen3.5-9B and
train it on video question--answer pairs from a motion-oriented collection
and a subset of LLaVA-Video. For both teacher training and the diagnostic
evaluation in Section~\ref{sec:pinfo}, we retain all frames in windows of
up to 24 frames. For longer windows, we sample 24 frames uniformly by
frame index, including the first and last frames. Supervised fine-tuning
(SFT) and group relative policy optimization (GRPO) use distinct QA
example identifiers, although some source videos appear in both stages.
Table~\ref{tab:app-teacher} summarizes the training settings.

\begin{table}[H]
\centering
\captionsetup{font=footnotesize}
\caption{Training settings for the general-purpose full-frame teacher.
Batch sizes count annotated examples in SFT and distinct prompts in GRPO.}
\label{tab:app-teacher}
\normalfont\rmfamily\fontsize{8}{10}\selectfont
\renewcommand{\arraystretch}{1.15}
\begin{tabular}{@{}lcc@{}}
\toprule
Setting & SFT & GRPO \\
\midrule
Training examples & 96,000 & 21,343 \\
Maximum observations per example & 24 & 24 \\
Global batch size & 32 & 32 \\
Rollouts per prompt & -- & 8 \\
Learning rate & $2\times10^{-5}$ & $10^{-6}$ \\
Selected update & 3,000 & 200 \\
Vision encoder frozen & Yes & No \\
\bottomrule
\end{tabular}
\end{table}

\paragraph{Supervised fine-tuning.}
During SFT, the model conditions on the observed frames and preceding
context, and we compute the loss on the final assistant response. We update
the language model while keeping the image encoder and native spatial
merger frozen. We use AdamW with a weight decay of 0.1, clip gradients at
1, and apply cosine learning-rate decay after a 3\% warm-up. The maximum
sequence length is 8,192 tokens. At a global batch size of 32, 3,000
updates correspond to one pass through the training data.

\paragraph{Policy optimization.}
We initialize GRPO from the SFT checkpoint at step 3,000 and sample eight
responses per prompt with temperature 1 and top-$p$ sampling ($p=1$).
We limit prompts to 12,288 tokens and responses to 256 tokens, and set the
coefficient of the KL penalty relative to the reference policy to 0.01.
The image encoder is trainable during GRPO. The merged checkpoint at
GRPO step 200 serves as the full-frame teacher for codec adaptation.

\paragraph{Reward computation.}
Each question has a scoring rubric comprising one to six atomic facts.
A text judge measures coverage $C$ against the reference answer. It assigns
each fact a score of $0$, $0.5$, or $1$, gives core facts twice the weight
of other facts, and also returns a relevance score $T\in[0,1]$. For short
and descriptive answers, a separate multimodal judge assesses visual
support $F$ using up to 12 frames sampled uniformly from the input window.
Supported, insufficiently supported, and refuted facts receive scores of
$1$, $0.5$, and $0$, respectively. For responses that pass the format and
consistency checks, we compute the reward as
\[
r=\begin{cases}
C,&\text{fixed-form answers},\\
0.8C+0.2F,&\text{short answers},\\
\dfrac{2CF}{C+F}(0.9+0.1T),&\text{descriptive answers},
\end{cases}
\]
where the reward for a descriptive answer is zero when $C+F=0$. After
removing the rationale, we assign a reward of $-1$ to an empty or malformed
answer or one that gives conflicting alternatives. Critical contradictions,
generic non-answers, and major visual errors receive a reward of zero. If
a required judgment is unavailable, we mask the entire prompt group.

\section{Codec Training Data and Implementation Details}
\label{app:codec-training}

\paragraph{Training and development data.}
Table~\ref{tab:app-codec-data} gives the split sizes for the training
experiment in Section~\ref{sec:codec-training-dynamics}. Both stages use
an internal video QA collection and the matched subset of LLaVA-Video-178K.
We apply the same 24-frame sampling rule as in Appendix~\ref{app:teacher}.
For Stage~A, we group examples with identical ordered frame sequences,
discard single-frame windows, and remove questions, answers, and dialogue
history from the prompts. For Stage~B, each example retains its video,
task context, and annotated answer.
\begin{table}[H]
\centering
\captionsetup{font=footnotesize}
\caption{Sources and sizes of codec training and development splits.}
\label{tab:app-codec-data}
\normalfont\rmfamily\fontsize{8}{10}\selectfont
\renewcommand{\arraystretch}{1.15}
\begin{tabular}{@{}l l r r r@{}}
\toprule
Split & Counting unit & Internal video QA & LLaVA-Video & Total \\
\midrule
Stage A training & Unique windows & 35,926 & 32,954 & 68,880 \\
Stage B training & QA examples & 56,984 & 39,015 & 95,999 \\
Readout validation & Unique windows & 627 & 494 & 1,121 \\
Response-level development & QA examples & 694 & 506 & 1,200 \\
\bottomrule
\end{tabular}
\end{table}

We derive the readout validation split from the response-level development
set by removing duplicate windows and single-frame windows. We checked
both training splits against both development splits for exact matches in
image paths, ordered frame sequences, and available video identifiers.
We found no matches in the manifests. This audit checks identifiers only
and cannot rule out duplicate media under different identifiers. We use
both development splits to monitor training.

\paragraph{Training objectives.}
Only windows containing a predictive frame contribute to the Stage~A loss.
For each predictive frame, we align the final normalized hidden states at
the corresponding visual end tokens in the teacher and student sequences.
We estimate the root-mean-square (RMS) value of the
teacher-state components on training windows and hold it fixed. In Stage~B,
the full-frame teacher and student score the same response prefix using
their respective visual inputs. The distillation loss uses the forward KL
divergence from teacher to student over the full vocabulary, with
temperature $\tau=2$ and multiplier $\tau^2$. The cross-entropy loss has
weight 0.25 and always uses the annotated answer.

\paragraph{Optimization settings.}
Both stages use the post-GRPO 9B backbone from Appendix~\ref{app:teacher}
and allocate 16 tokens per predictive frame. Only the P-tokenizer is
trainable. The shared image encoder, spatial merger, language model, and
output head remain frozen. Table~\ref{tab:app-codec-optimization} gives
the optimizer settings, sampling schedule, and checkpoint steps.
\begin{table}[H]
\centering
\captionsetup{font=footnotesize}
\caption{Optimization settings for codec adaptation of the 9B model.
Each step is one optimizer update. The global batch size counts training
windows in Stage~A and QA examples in Stage~B.}
\label{tab:app-codec-optimization}
\normalfont\rmfamily\fontsize{8}{10}\selectfont
\renewcommand{\arraystretch}{1.15}
\begin{tabular}{@{}p{0.29\textwidth}p{0.30\textwidth}p{0.30\textwidth}@{}}
\toprule
Setting & Stage A & Stage B \\
\midrule
Optimizer & AdamW, $(\beta_1,\beta_2)=(0.9,0.95)$, weight decay 0.01 & AdamW, $(\beta_1,\beta_2)=(0.9,0.95)$, weight decay 0.01 \\
Global batch size & 64 windows & 64 QA examples \\
Data-parallel workers & 8 & 8 \\
Peak learning rate & \(5\times10^{-5}\) & \(1\times10^{-5}\) \\
Learning-rate schedule & 32 warm-up steps, cosine decay with a floor of \(5\times10^{-6}\) & 25 warm-up steps, cosine decay with a floor of \(1\times10^{-6}\) \\
Gradient norm clipping & 1.0 & 1.0 \\
Optimizer updates performed & 1,077 & 1,117 \\
Teacher-state RMS calibration & RMS of 1.96224 on 256 training windows & --- \\
Student sampling for distillation & --- & 0\% for the first 200 steps, increasing to 50\% over the next 200 steps and held there thereafter. Temperature 1, up to 128 new tokens. \\
Steps evaluated for validation loss & Every 50 steps from 0 to 1,050, plus step 1,077 & Every 50 steps from 0 to 1,100 \\
Selected checkpoint & 1,050 & 1,100 \\
Random seed & 42 & 42 \\
\bottomrule
\end{tabular}
\end{table}

\paragraph{Validation and checkpoint selection.}
During Stage~B validation, we compute both losses on reference-answer
prefixes and aggregate them over valid response tokens. To evaluate answer
accuracy in both stages, we generate up to 128 new tokens by greedy
decoding. A text-only judge compares each answer with its reference and
assigns a score of 1, 0.5, or 0 for a correct, partially correct, or
incorrect answer, respectively.

Stage~A step 1,050 has the lowest readout validation loss among the
checkpoints evaluated. We initialize the Stage~B P-tokenizer from those
weights and start a new optimizer. We selected step 1,100 for Stage~B
before evaluating QA accuracy across all checkpoints.

\FloatBarrier

\section{Visual Compression Evaluation Protocol and Metrics}
\label{app:compression_eval}

\paragraph{Public benchmark comparisons.}
Section~\ref{sec:video-understanding} evaluates the student and full-frame
teacher on the same sampled frames across long-video, temporal, and general
video understanding benchmarks. It also reports published scores for
external models under their respective evaluation protocols. 
Section~\ref{sec:compression} therefore includes a separate comparison
of compression methods under a shared per-example visual-token cap.

\paragraph{Compression evaluation setup.}
The compression comparison uses ten subsets of 120 examples each, with
up to 24 selected frames per example. The full-frame teacher is the
Qwen3.5-9B checkpoint from GRPO step 200. JoyInside-Perception-VL-9B
combines this frozen backbone with the P-tokenizer from Stage~B step 1,100.
All methods use greedy decoding at batch size one and generate up to 128
new tokens per example. We withhold the reference answer during generation.

\paragraph{Scoring.}
For nine subsets, DeepSeek-V4.1-Flash-1017 compares each generated answer
with its reference. The judge receives up to 600 characters per answer,
with temperature set to zero and thinking disabled. It sees only the two
answers. Let $N_c$ and $N_p$ denote the numbers of answers judged correct
and partially correct, respectively, among $N$ examples. Weighted
accuracy gives half credit for a partially correct answer. Strict accuracy
requires the judge to award full credit.

For Jester, we use upscaled images, list the candidate classes in the
prompt, and match each output to a class after generation. Conflicting
or unmapped predictions count as errors. We report classification accuracy
and macro-F1 over 27 classes. The metrics below are defined on a 0--1
scale and reported as percentages in the compression comparison.
\begin{equation}
\begin{aligned}
A_{\mathrm{weighted}} &= \frac{N_c+0.5N_p}{N},
\qquad A_{\mathrm{strict}}=\frac{N_c}{N},\\
\mathrm{Macro\text{-}F1}
&= \frac{1}{K}\sum_{k=1}^{K}
\frac{2\mathrm{TP}_k}{2\mathrm{TP}_k+\mathrm{FP}_k+\mathrm{FN}_k}.
\end{aligned}
\label{eq:accuracy_balanced}
\end{equation}
Here $K$ is the number of classes, and $\mathrm{TP}_k$, $\mathrm{FP}_k$,
and $\mathrm{FN}_k$ count true positives, false positives, and false
negatives for class $k$. If the denominator of a class's F1 score is
zero, that class contributes zero to the average. Each Jester prediction
contributes its binary classification outcome to both the weighted and
strict aggregate scores across all 1,200 examples.

\paragraph{Visual-token budget and retention.}
For example $i$, let $H_i$ denote the number of nonvisual prompt tokens
shared by all methods and $L_i^{\mathrm{IP}}$ the student's total prompt
length. Their difference gives the example's visual-token cap $B_i$.
Let $V_i^M$ denote the number of visual tokens that method $M$ passes to
the language model and $V_i^{\mathrm{full}}$ the corresponding count for
the full-frame teacher. We compute the fraction of visual tokens retained
($R_{\mathrm{vis}}^M$) and the fractional reduction ($S_{\mathrm{vis}}^M$)
over the evaluation set as follows.
\begin{equation}
\begin{aligned}
B_i &= L_i^{\mathrm{IP}}-H_i,\\
R_{\mathrm{vis}}^M
&= \frac{\sum_i V_i^M}{\sum_i V_i^{\mathrm{full}}},
\qquad S_{\mathrm{vis}}^M=1-R_{\mathrm{vis}}^M.
\end{aligned}
\label{eq:compression_budget_balanced}
\end{equation}
For each baseline, $V_i^M\leq B_i$. Integer frame counts and spatial grids
can leave some of the budget unused. We sum visual-token counts across
the same examples before taking their ratio. Table~\ref{tab:app-compression-cost}
gives the resulting counts and percentages. Resolution reduction and
spatial pooling retain all selected frames. Uniform subsampling reduces
the number of frames.

\par\medskip\noindent
\begin{minipage}{\linewidth}
\captionsetup{type=table}
\centering
\captionsetup{font=footnotesize}
\caption{Visual tokens at the language-model input across 1,200 examples,
including the upscaled Jester inputs. The mean is per example.
Retention and reduction are percentages of the full-frame teacher's total
visual-token count.}
\label{tab:app-compression-cost}
\normalfont\rmfamily\fontsize{8}{10}\selectfont
\renewcommand{\arraystretch}{1.15}
\setlength{\tabcolsep}{6pt}
\begin{tabular}{@{}lrrrr@{}}
\toprule
Method &
\shortstack{Total visual\\tokens} &
\shortstack{Mean visual\\tokens} &
\shortstack{Retained\\(\%)} &
\shortstack{Reduction\\(\%)} \\
\midrule
Full-frame teacher & 5,788,672 & 4,823.9 & 100.00 & 0.00 \\
Perception-VL & 912,592 & 760.5 & 15.77 & 84.23 \\
Resolution reduction & 863,487 & 719.6 & 14.92 & 85.08 \\
Uniform subsampling & 785,920 & 654.9 & 13.58 & 86.42 \\
Spatial average pooling & 904,057 & 753.4 & 15.62 & 84.38 \\
\bottomrule
\end{tabular}
\end{minipage}
\par\medskip

\paragraph{Annotation sources and evaluation overlap.}
We use the annotations distributed with each dataset except Diving48, for
which we use generated question--answer pairs that were verified separately.
The scores describe this controlled comparison on the ten subsets and
should be interpreted separately from official benchmark scores or
independent blind-test results. The predictive-channel diagnostics use a separate evaluation set
(Appendix~\ref{app:pinfo}). Section~\ref{sec:compression} measures
throughput and latency directly in a separate single-GPU experiment.

\FloatBarrier

\section{Predictive-Channel Diagnostics}
\label{app:pinfo}

We test how the trained models use predictive tokens by applying the
N0--N5 conditions from Section~\ref{sec:pinfo} to the general-purpose 9B
model and a 4B model for short-video action classification. We train the
4B model on business-domain data using the same two-stage procedure and
predictive-encoder interface as the 9B model.

\paragraph{Evaluation data and scoring.}
The diagnostic set is separate from the 1,200-example development set in
Section~\ref{sec:codec-training-dynamics}. We therefore compare absolute
scores only within the same evaluation set. For the 9B model, we apply
the decoding and scoring protocol of Appendix~\ref{app:compression_eval}
both before and after codec adaptation. The text-only judge measures
agreement with the reference answer and has no access to the video.
For the 4B model, we parse the predicted class labels deterministically
and report classification accuracy and macro-F1. On the 9B diagnostic
set, the full-frame teacher uses an average of 4,068 visual tokens per
example. The student uses 886 with normal I/P input (N0) and 599 when all
P tokens are removed (N4). Table~\ref{tab:app-p-interventions} reports
results for both models after adaptation.

\FloatBarrier

\begin{table}[H]
\centering
\captionsetup{font=footnotesize}
\caption{Predictive-channel interventions after two-stage training.
The general-purpose 9B model is evaluated by weighted and strict QA
accuracy. The 4B business model is evaluated by classification accuracy and
macro-F1. Accuracies are percentages and macro-F1 is on a 0--1 scale.
Only N4 changes the visual-token count relative to N0.}
\label{tab:app-p-interventions}
\normalfont\rmfamily\fontsize{8}{10}\selectfont
\renewcommand{\arraystretch}{1.15}
\setlength{\tabcolsep}{5pt}
\begin{tabular}{@{}lrrrr@{}}
\toprule
 & \multicolumn{2}{c}{General 9B} & \multicolumn{2}{c}{Business 4B} \\
Condition & Weighted & Strict & Class acc. & Macro-F1 \\
\midrule
N0 Normal P & 73.88 & 67.25 & 93.54 & 0.8800 \\
N1 Zero update & 69.71 & 62.92 & 82.28 & 0.6949 \\
N2 Matched noise & 70.00 & 63.42 & 89.27 & 0.8160 \\
N3 GOP reversal & 70.54 & 63.92 & 87.61 & 0.8101 \\
N4 Remove P & 68.83 & 62.25 & 72.49 & 0.3944 \\
N5 Cross-video P & 66.92 & 59.58 & 80.28 & 0.6821 \\
\bottomrule
\end{tabular}
\end{table}

\paragraph{Motion-dependent and static tasks.}
We group the 9B diagnostic questions by the evidence required for their
annotated task type. Motion-dependent questions concern actions,
directions, or temporal order. Static questions concern appearance, scene
context, or on-screen text. We apply the same distinction to the 4B action
classes, excluding silence and hesitant replies from this comparison.
Table~\ref{tab:app-motion-static} gives the scores for each group.

For each group, we measure the drop from its own N0 score.
All four token-preserving interventions reduce the 9B model's weighted
accuracy more on motion-dependent questions than on static questions
(Figure~\ref{fig:pinfo_motion}). This difference is 4.91 percentage
points for reversing updates within each GOP (N3) and 9.81 points for
substituting updates from another video (N5). Both interventions change
which predictive content appears at each affected frame position while
preserving the token count. The 4B model also shows larger drops on
motion-dependent classes for all four interventions.

\begin{table}[H]
\centering
\captionsetup{font=footnotesize}
\caption{Performance on motion-dependent and static tasks after two-stage
training. Values are weighted QA accuracy for the general-purpose 9B
model and classification accuracy for the 4B business model, both in
percent. Each model is evaluated on its own tasks.}
\label{tab:app-motion-static}
\normalfont\rmfamily\fontsize{8}{10}\selectfont
\renewcommand{\arraystretch}{1.15}
\setlength{\tabcolsep}{5pt}
\begin{tabular}{@{}lrrrr@{}}
\toprule
 & \multicolumn{2}{c}{General 9B} & \multicolumn{2}{c}{Business 4B} \\
Condition & Motion & Static & Motion & Static \\
\midrule
N0 Normal P & 75.29 & 71.94 & 88.81 & 83.33 \\
N1 Zero update & 68.30 & 71.64 & 67.40 & 83.33 \\
N2 Matched noise & 69.24 & 71.05 & 80.05 & 80.95 \\
N3 GOP reversal & 69.88 & 71.44 & 77.86 & 83.33 \\
N4 Remove P & 67.94 & 70.06 & 10.22 & 90.48 \\
N5 Cross-video P & 64.19 & 70.65 & 56.45 & 79.76 \\
\bottomrule
\end{tabular}
\end{table}

\begin{figure}[H]
\centering
\includegraphics[width=0.75\linewidth]{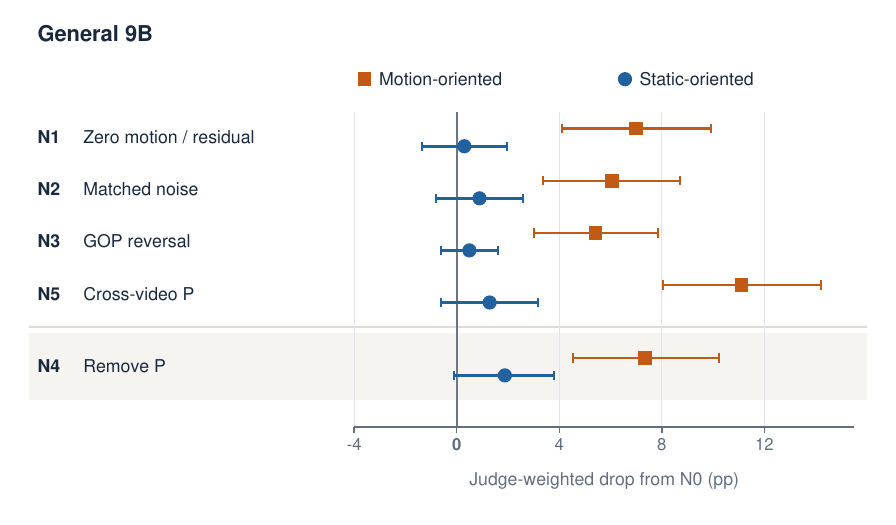}
\caption{Decrease in 9B weighted QA accuracy under each token-preserving
intervention, relative to N0 within each question group. The drop on
motion-dependent questions exceeds that on static questions by 4.91
percentage points for N3 (95\% interval, 2.24--7.59) and by 9.81 points
for N5 (95\% interval, 6.30--13.47).}
\label{fig:pinfo_motion}
\end{figure}

\paragraph{Sensitivity before and after codec adaptation.}
For each model, we evaluate the P-tokenizer at initialization and after
Stage~B with the same frozen backbone, I-frame encoder, and evaluation
inputs. Under N4, both checkpoints receive identical inputs with all P
tokens removed. Separate calls to the DeepSeek judge yield small
differences between the 9B checkpoints under this control (0.33 percentage
points in weighted accuracy and 0.25 in strict accuracy). The P-tokenizer
does not contribute to the model's predictions under N4.

Table~\ref{tab:app-cold} gives the scores at initialization. To measure
how sensitivity changes over both training stages, we compute the drop
from each checkpoint's own N0 score and subtract the initial drop from
the final drop (Figure~\ref{fig:pinfo_training}). A larger drop indicates
that disrupting predictive content has a greater effect after training.
At initialization, each of the four token-preserving interventions raises
the 9B model's weighted accuracy by less than 0.9 percentage points.
After Stage~B, all four reduce weighted accuracy. All four interventions
also produce larger drops in classification accuracy for the trained 4B
model than at initialization. This comparison measures the combined
effect of the two training stages.

\begin{table}[H]
\centering
\captionsetup{font=footnotesize}
\caption{Predictive-channel interventions before Stage~A. Each model uses
the same evaluation set as its trained counterpart in
Table~\ref{tab:app-p-interventions}. Accuracies are percentages and
macro-F1 is on a 0--1 scale.}
\label{tab:app-cold}
\normalfont\rmfamily\fontsize{8}{10}\selectfont
\renewcommand{\arraystretch}{1.15}
\begin{tabular}{@{}lrrrr@{}}
\toprule
 & \multicolumn{2}{c}{General 9B} & \multicolumn{2}{c}{Business 4B} \\
Condition & Weighted & Strict & Class acc. & Macro-F1 \\
\midrule
N0 Normal P & 68.458 & 61.750 & 71.619 & 0.3784 \\
N1 Zero update & 69.125 & 62.750 & 71.885 & 0.3819 \\
N2 Matched noise & 69.333 & 62.667 & 72.019 & 0.3841 \\
N3 GOP reversal & 68.875 & 62.500 & 71.619 & 0.3825 \\
N4 Remove P & 68.500 & 62.000 & 72.485 & 0.3942 \\
N5 Cross-video P & 68.917 & 62.250 & 71.486 & 0.3759 \\
\bottomrule
\end{tabular}
\end{table}

\begin{figure}[H]
\centering
\includegraphics[width=0.75\linewidth]{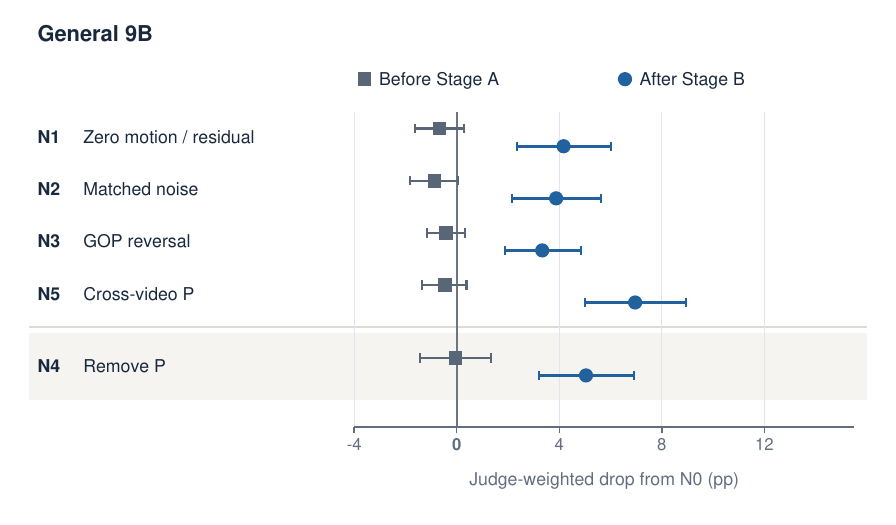}
\caption{Change in the 9B model's sensitivity to predictive content after
codec adaptation. For each intervention, the drop in weighted accuracy is
measured from the same checkpoint's N0 score. The drop increases after
training for all four token-preserving interventions.
Tables~\ref{tab:app-cold} and~\ref{tab:app-p-interventions} give the
absolute scores before and after adaptation, respectively.}
\label{fig:pinfo_training}
\end{figure}

\FloatBarrier

\endgroup

\end{document}